\documentclass[runningheads]{llncs}
\usepackage[T1]{fontenc}
\usepackage{amsmath}
\usepackage{float}
\usepackage{graphicx}
 \usepackage{multirow}
\usepackage{color}
\usepackage{xurl}
\usepackage{hyperref}
\usepackage{amssymb}

\usepackage{array}
\newcolumntype{C}[1]{>{\centering\arraybackslash}p{#1}}

\begin{document}
\title{Forecasting AI Adoption Across U.S. States}
\titlerunning{Forecasting AI Adoption Across U.S. States}
%If the paper title is too long for the running head, you can set
%an abbreviated paper title here
%
\author{
Khandker Sadia Rahman
}

\authorrunning{Rahman}

\tocauthor{Khandker Sadia Rahman}

\institute{
Rockefeller Institute of Government, NY 12203, USA\\
\email{sadia.eee.buet@gmail.com}
}
\maketitle              % typeset the header of the contribution
\begin{abstract}
As Artificial Intelligence (AI) adoption expands across sectors, understanding where and how adoption occurs has become an important research and policy question. However, AI adoption forecasting remains largely underexplored, partly due to the limited availability of timely and geographically detailed adoption data. The United States (U.S.) Census Bureau's Business Trends and Outlook Survey (BTOS) recently began tracking AI use across businesses, providing a new opportunity to study AI adoption dynamics at a fine geographic scale. In this paper, we formulate state-level AI adoption as a temporal forecasting problem and present, to the best of our knowledge, one of the first model-based approaches for forecasting AI adoption across U.S. states. We further use graph-derived features to capture cross-state adoption patterns and evaluate their predictive value beyond a state’s own adoption trend. Specifically, we evaluate lagged features from national adoption trends, geographically neighboring states, and states with similar workforce composition. Our experiments show that these cross-state adoption features improve forecasting performance over models that rely only on a state's prior adoption values. Combining national, geographic, and workforce-based cross-state features provides the strongest overall performance, while state-level results show that their benefits vary geographically. These findings provide baseline models for AI adoption forecasting and offer insight into how cross-state adoption factors shape adoption dynamics across U.S. states.
\end{abstract}

\section{Introduction}
Artificial Intelligence (AI) is increasingly being adopted across sectors, reshaping business operations, industrial processes, and broader economic activity \cite{bharadiya2023rise,oyekunle2024digital,qin2024artificial}. As AI use expands, understanding where and how adoption occurs has become an important research and policy question, especially because AI adoption is not occurring uniformly across the economy, but varies across firms, industries, and geographic areas, with adoption often concentrated among larger firms and specific sectors \cite{hampole2025artificial,mcelheran2024ai,filippucci2024impact}. These differences are important because AI adoption can affect productivity, innovation, labor demand, skill requirements, and regional economic development. Therefore, measuring and forecasting AI adoption across specific geographic locations is essential for understanding its potential economic and social impacts. However, research on AI adoption forecasting models remains underexplored, with most prior work focusing on AI applications, adoption drivers, or barriers rather than predicting future adoption patterns \cite{shao2022tracing}.

One key challenge for these types of studies is the limited availability of timely and geographically detailed business-level data, which has historically constrained analysis of AI adoption dynamics at fine spatial and temporal scales \cite{bonney2024tracking}. Since September 2023, the United States (U.S.) Census Bureau's Business Trends and Outlook Survey (BTOS) has included AI-related questions to track AI use at the national, state, and industry levels. These questions ask whether businesses used AI in producing goods or services in the previous two weeks (current-use) and whether they expect to use AI in the next six months (expected-use). The survey reports the percentage of businesses answering ``Yes'', ``No'', or ``Maybe'' \cite{census_btos_data}. In this paper, we use this emerging survey data to introduce a framework for forecasting AI adoption at the state level. To the best of our knowledge, this is among the first studies to formulate state-level AI adoption forecasting as a temporal prediction problem. Specifically, we use the state-level percentage of businesses answering ``Yes'' to the current-use question as our measure of AI adoption and forecast future state-level adoption from historical information.

\begin{figure}[t]
    \centerline{\includegraphics[width=\columnwidth]{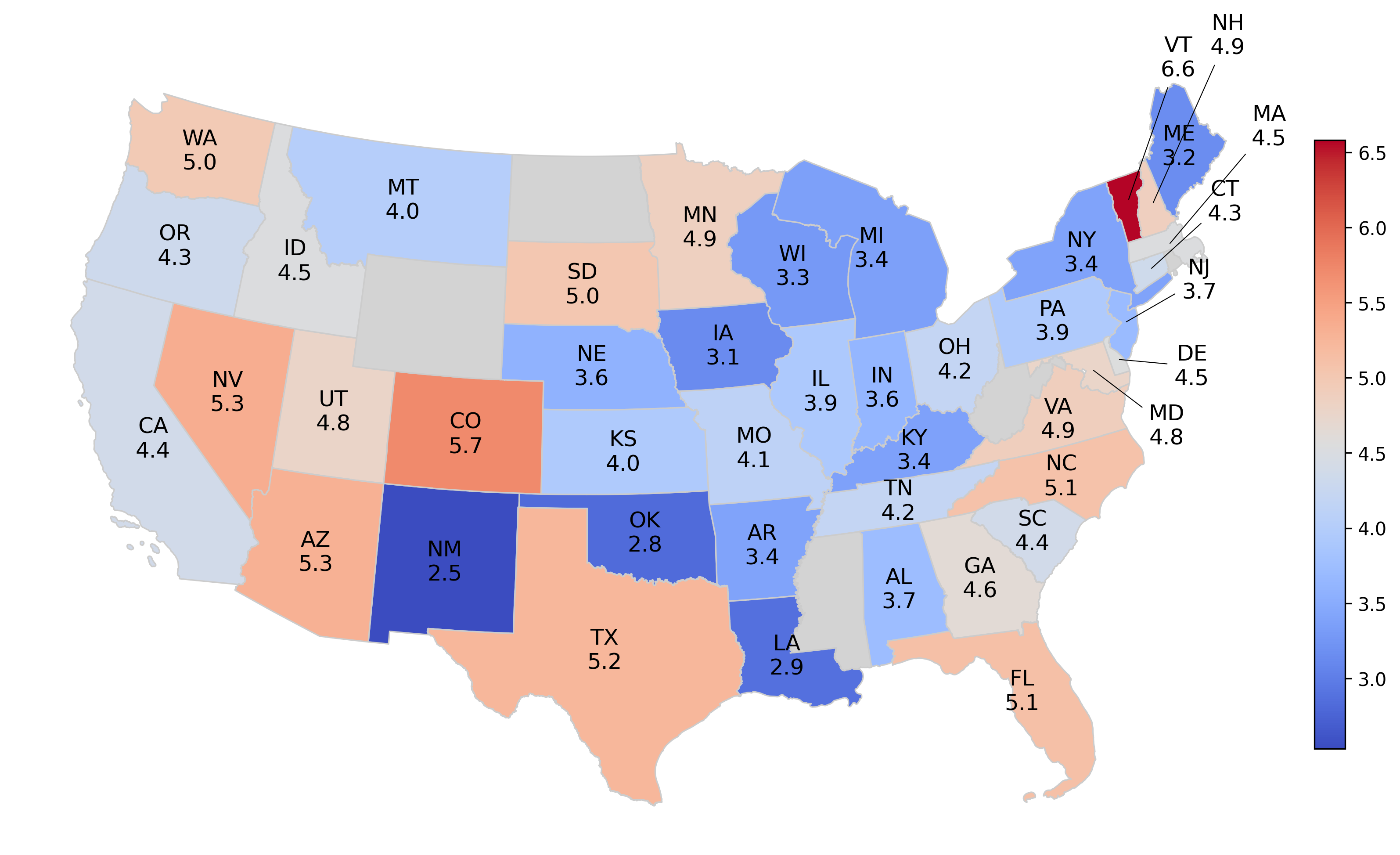}}
    \caption{Average growth in state-level AI adoption from 2024 to 2025, measured as the change in BTOS current-use rates.}
    \label{fig:ai-state-growth}
\end{figure}

In analyzing the BTOS data, we observe substantial differences in AI adoption across states. As shown in Figure~\ref{fig:ai-state-growth}, these differences suggest that forecasting AI adoption separately for each state is important for understanding how adoption evolves across the United States. More specifically, this paper develops a predictive framework for forecasting AI adoption rates across U.S. states while examining whether cross-state adoption features provide predictive value beyond a state's own prior adoption trend. We define cross-state adoption features as lagged AI adoption information from other states, based on the intuition that adoption patterns in other states may provide useful information for forecasting a target state's future adoption \cite{gao2022spatial}. Specifically, we use three graph-based views of cross-state relationships: $(i)$ a national cross-state graph, $(ii)$ a geographic cross-state graph, and $(iii)$ a workforce cross-state graph. A national cross-state graph connects each state to all other states, capturing broad adoption dynamics that may reflect nationwide technological and economic trends. A geographic cross-state graph connects states that share a border, capturing adjacent-state patterns and potential spatial spillovers in economic conditions, infrastructure, policy environments, labor markets, and technology diffusion \cite{bonney2024tracking,mcelheran2024ai}. A workforce cross-state graph connects states with similar workforce composition, capturing structural similarities in industry employment distribution and occupational skill profiles that may shape AI adoption through labor demand, task requirements, and skill needs \cite{hampole2025artificial}. Together, these graphs allow us to compare whether state-level AI adoption is better predicted using broad national patterns, geographic relationships, structurally similar workforce relationships, or combinations of these sources. Rather than assuming that one type of cross-state feature is necessarily best, we use this framework to examine how  different national, geographic, and workforce-based cross-state patterns contribute to state-level AI adoption forecasting. We organize our analysis around the following research questions (RQ). \textbf{RQ1:}\textit{ Do cross-state adoption features improve state-level AI adoption forecasting beyond a state's own prior adoption trend?} \textbf{RQ2:} \textit{Which type of cross-state adoption feature contributes most to forecasting performance? }\textbf{RQ3:} \textit{Do states benefit differently from cross-state adoption features?}

Our contributions are threefold: $(1)$ we formulate state-level AI adoption forecasting as a temporal prediction problem; $(2)$ we operationalize three cross-state graphs to capture national, geographic, and workforce-based adoption features for forecasting; and $(3)$ we provide empirical evidence that these cross-state adoption features improve forecasting performance, with heterogeneous benefits across states.    
\section{Related Work}
We organize related work into two areas: AI adoption across sectors and AI adoption measurement and forecasting. The first reviews drivers, barriers, and implications, while the second situates our work within efforts to measure and forecast adoption at fine temporal and geographic scales.
\paragraph{\textbf{AI Adoption Across Sectors: Drivers, Barriers, and Implications.}}
As AI adoption expands across sectors, prior work has examined its patterns, drivers, barriers, applications, and implications across public administration, healthcare, education, and other sectors \cite{madan2023ai,ly2025bridging,neumann2024exploring,moldovan2025healthcare,kumar2022applications,hassan2024barriers}. This literature shows that AI adoption is shaped by institutional context, technological readiness, leadership support, organizational capability, trust, regulation, and perceived benefits \cite{radhakrishnan2020determinants,neumann2024exploring,ly2025bridging}. AI can support decision-making, forecasting, communication, service personalization, operational efficiency, and public or organizational value creation. At the same time, adoption raises concerns related to privacy, accountability, algorithmic bias, fairness, transparency, reliability, job displacement, and inequality \cite{moldovan2025healthcare,behailu2023impact}. Overall, prior work has largely focused on characterizing AI adoption within specific sectors, identifying its drivers and barriers, and examining concerns related to its use. In contrast, our work takes a broader geographic perspective by studying AI adoption across U.S. states and formulating state-level adoption as a forecasting problem.
\paragraph{\textbf{AI Adoption Measurement and Forecasting.}}
A related line of research examines how new technologies, including AI, diffuse across firms, industries, regions, and users over time \cite{lee2024diffusion}. AI diffusion and adoption have been studied using broader technology adoption frameworks, including diffusion models, acceptance models, surveys, and empirical analyses of technological, organizational, user-level, and environmental factors \cite{patnaik2024exploring,ibrahim2025technology,sanchez2025artificial,neumann2024exploring}. Recent empirical work also measures AI adoption using firm surveys, administrative data, job postings, and other observational information, showing that AI use varies across firms, industries, and geographic areas \cite{mcelheran2024ai,bonney2024tracking,hampole2025artificial}. However, much of this literature focuses on measuring current adoption or explaining adoption decisions rather than forecasting how adoption changes over time. Although technology diffusion forecasting has been studied in other settings \cite{christodoulos2010forecasting}, AI adoption forecasting remains underexplored, especially at fine geographic and temporal resolutions \cite{shao2022tracing,bonney2024tracking}. BTOS helps address this gap by providing repeated measures of business AI use at national, state, and industry levels \cite{census_btos_data,bonney2024tracking}. Building on BTOS, we are among the first to formulate state-level AI adoption as a temporal prediction problem using historical adoption and lagged national, geographic, and workforce composition information. 
\begin{figure}[htbp]
    \centering
    \includegraphics[width=\textwidth]{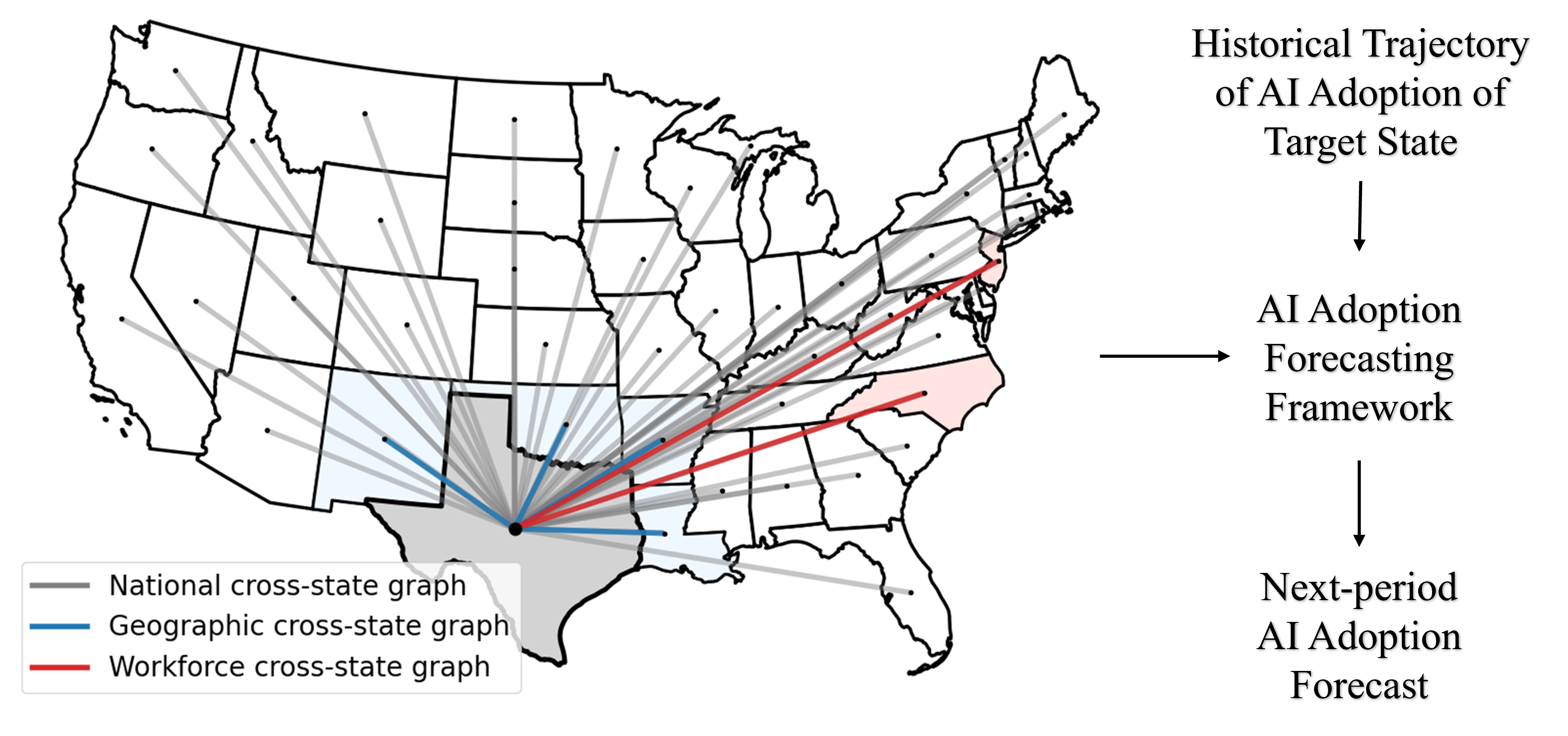}
    \caption{Overview of the forecasting framework. For each target state, we construct national, geographic, and workforce-based cross-state graphs, denoted by different edge colors. These graphs are then used to derive lagged cross-state adoption features for forecasting next-period AI adoption. }
    \label{fig:overview}
\end{figure}
\section{Problem Setting}
\label{sec:problem}
In this paper, we aim to forecast AI adoption across U.S. states using each state's own prior adoption trend and different sources of cross-state adoption information. We denote the set of U.S. states as 
$\mathcal{S}=\{s_1,s_2,\ldots,s_{|\mathcal{S}|}\}$. 
For each state $s_i \in \mathcal{S}$, let $a_{t_j}^{s_i}$ denote the AI adoption rate of state $s_i$ at time step $t_j$. We define the AI adoption rate as the percentage of businesses answering ``Yes'' to the current-use AI question in BTOS. Given a historical horizon of length $K$, we define the target-state adoption history as
$\mathcal{T}_{t_N}^{s_i} = \{a_{t_{N-K+1}}^{s_i}, a_{t_{N-K+2}}^{s_i}, \ldots, a_{t_N}^{s_i}\}$. 

Our goal is to predict the AI adoption rate of state $s_i$ at the next time step, $t_{N+1}$, using its own prior adoption trend and cross-state adoption features derived from national, geographic, and workforce-composition relationships. Formally, the prediction task is defined as
\begin{equation}
\hat{a}_{t_{N+1}}^{s_i} = f\left(\mathcal{T}_{t_N}^{s_i}, \mathbf{z}_{t_N}^{s_i}\right),
\end{equation}
where $\hat{a}_{t_{N+1}}^{s_i}$ is the predicted AI adoption rate for state $s_i$ at time step $t_{N+1}$, and $\mathbf{z}_{t_N}^{s_i}$ denotes lagged cross-state adoption features constructed using information available up to time $t_N$. These features may include national adoption patterns $z_{\text{nat},t_j}^{s_i}$, geographically neighboring-state adoption patterns $z_{\text{geo},t_j}^{s_i}$, workforce-composition-similar state adoption patterns $z_{\text{wcn},t_j}^{s_i}$, or combinations of these features.

\section{Methodology}
\label{sec:method}
We propose a forecasting framework for evaluating the predictive value of cross-state adoption features in state-level AI adoption prediction. We define three sources of lagged cross-state adoption information: $(i)$ national adoption patterns, $(ii)$ geographic adoption patterns, and $(iii)$ workforce-composition-based adoption patterns, and describe how they are used to forecast next-period AI adoption rates. Figure~\ref{fig:overview} provides an overview of the proposed forecasting framework.
\subsubsection{\textbf{National Adoption Patterns.}}
We represent national adoption patterns as a national cross-state graph
$G^{\text{nat}} = (\mathcal{S}, E^{\text{nat}})$, where nodes correspond to U.S. states. 
In this graph, each state is connected to all other states, excluding itself. This fully connected graph captures broad adoption dynamics shared across the country and allows us to examine whether future state-level AI adoption is better predicted using only a state's own prior adoption trend or by incorporating national cross-state adoption patterns. 
Formally, for a target state $s_i$, the national neighbor set is defined as 
$\mathcal{N}^{\text{nat}}(s_i) = \{s_k \in \mathcal{S} : s_k \neq s_i\}$.

The national adoption feature is then computed as the average AI adoption rate among connected states with available observations at time step $t_j$:
\begin{equation}
z_{\text{nat},t_j}^{s_i}
=
\begin{cases}
\displaystyle
\frac{1}{|\mathcal{N}^{\text{nat}}_{t_j}(s_i)|}
\sum_{s_k \in \mathcal{N}^{\text{nat}}_{t_j}(s_i)}
a_{t_j}^{s_k},
&
|\mathcal{N}^{\text{nat}}_{t_j}(s_i)| > 0, \\[8pt]
0,
&
\text{otherwise}.
\end{cases}
\label{eqn:national-lag}
\end{equation}
where $\mathcal{N}^{\text{nat}}_{t_j}(s_i)$ denotes the set of states connected to target state $s_i$ with available AI adoption observations at time step $t_j$, excluding $s_i$, and $a_{t_j}^{s_k}$ is the AI adoption rate of state $s_k$ at time step $t_j$.
\subsubsection{\textbf{Geographic Patterns.}}
We next consider a geographic cross-state graph that restricts cross-state adoption information to geographically adjacent states. Unlike the national cross-state graph, the geographic graph captures adjacent-state adoption dynamics and potential spatial spillover effects. We represent geographic adoption patterns as a spatial adjacency graph
$G^{\text{geo}} = (\mathcal{S}, E^{\text{geo}})$, where nodes correspond to U.S. states and edges connect states that share a geographic border. This graph allows us to examine whether future state-level AI adoption is better predicted by adjacent-state adoption patterns rather than broader national adoption dynamics. Formally, for a target state $s_i$, the geographic neighbor set is defined as $\mathcal{N}^{\text{geo}}(s_i) = \{s_k \in \mathcal{S} : (s_i, s_k) \in E^{\text{geo}}\}$.

The geographic adoption feature is then computed as the average AI adoption rate among geographically connected states with available observations at time step $t_j$:
\begin{equation}
z_{\text{geo},t_j}^{s_i}
=
\begin{cases}
\displaystyle
\frac{1}{|\mathcal{N}^{\text{geo}}_{t_j}(s_i)|}
\sum_{s_k \in \mathcal{N}^{\text{geo}}_{t_j}(s_i)}
a_{t_j}^{s_k},
&
|\mathcal{N}^{\text{geo}}_{t_j}(s_i)| > 0, \\[8pt]
0,
&
\text{otherwise}.
\end{cases}
\label{eqn:geographic-lag}
\end{equation}
where $\mathcal{N}^{\text{geo}}_{t_j}(s_i) \subseteq \mathcal{N}^{\text{geo}}(s_i)$ denotes the set of geographically adjacent states with available AI adoption observations at time step $t_j$, and $a_{t_j}^{s_k}$ is the AI adoption rate of state $s_k$ at time step $t_j$.

\subsubsection{\textbf{Workforce Composition Patterns.}}
We finally consider a workforce cross-state graph that restricts cross-state adoption information to structurally similar states. Unlike the national cross-state graph and the geographic cross-state graph, the workforce graph connects states according to similarity in workforce composition. This graph allows us to examine whether future state-level AI adoption is better predicted by adoption patterns in states with similar workforce composition rather than by broader national or adjacent-state adoption dynamics.

For each state $s_i$, we characterize workforce composition using industry employment distribution and occupational skill profile. Industry employment distribution captures how employment is allocated across major sectors, while the occupational skill profile captures the ability composition of the state's workforce. We use three O*NET ability categories: cognitive, psychomotor, and physical abilities \cite{Onet_abilities_data}. For each state and skill dimension $o_j$, we compute a weighted skill score by aggregating O*NET ability ratings across occupations using state-level occupational employment shares:
\begin{equation}
    q_{o_j}^{s_i} =
    \sum_{m_k \in \mathcal{M}}
    w_{m_k}^{s_i} \times r_{o_j}^{m_k},
\end{equation}
where $w_{m_k}^{s_i}$ is the employment share of occupation $m_k$ in state $s_i$, and $r_{o_j}^{m_k}$ is the O*NET rating for skill dimension $o_j$ in occupation $m_k$ \cite{hopson2021mapping,onet_abilities_procedure}. We then represent each state's workforce composition as
\begin{equation}
\mathbf{F}_{s_i} =
\left[
p_{d_1}^{s_i}, \ldots, p_{d_{|\mathcal{D}|}}^{s_i},
q_{o_1}^{s_i}, \ldots, q_{o_{|\mathcal{O}|}}^{s_i}
\right],
\end{equation}
where the vector combines industry employment shares  and weighted occupational skill scores. Here, $p^{s_i}_{d_j}$ denotes the  employment share of industry $d_j$ in state $s_i$.

We represent the Workforce Composition Network (WCN) as a structural similarity graph 
$\mathcal{G}^{\text{wcn}}=(\mathcal{S}, E^{\text{wcn}})$, where nodes correspond to U.S. states and edges connect states with similar workforce composition. For each pair of states $s_i$ and $s_j$, we compute the edge weight as the Pearson correlation between their workforce composition feature vectors: $w_{ij} = \mathrm{corr}(\mathbf{F}_{s_i}, \mathbf{F}_{s_j})$. Formally, for a target state $s_i$, the workforce neighbor set is defined as 
$\mathcal{N}^{\text{wcn}}(s_i) = \{s_k \in \mathcal{S} : (s_i,s_k)\in E^{\text{wcn}}\}$. From this set, we use up to $n$ states with the highest workforce-composition similarity and available observations at time step $t_j$.

The workforce adoption feature at time step $t_j$ is computed as the average AI adoption rate among up to $n$ valid workforce-similar states:
\begin{equation}
z_{\text{wcn},t_j}^{s_i}
=
\begin{cases}
\displaystyle
\frac{1}{|\mathcal{N}^{\text{wcn}}_{t_j}(s_i)|}
\sum_{s_k \in \mathcal{N}^{\text{wcn}}_{t_j}(s_i)}
a_{t_j}^{s_k},
&
|\mathcal{N}^{\text{wcn}}_{t_j}(s_i)| > 0, \\[8pt]
0,
&
\text{otherwise}.
\end{cases}
\end{equation}
where $\mathcal{N}^{\text{wcn}}_{t_j}(s_i)\subseteq \mathcal{N}^{\text{wcn}}(s_i)$ denotes the subset of up to $n$ workforce-similar states with available AI adoption observations at time step $t_j$, and $a_{t_j}^{s_k}$ is the AI adoption rate of state $s_k$ at time step $t_j$. We also evaluated a similarity-weighted alternative; however, because it showed negligible differences in predictive performance, we retain the unweighted mean for simplicity and interpretability.

\subsubsection{\textbf{Cross-State Forecasting Framework.}}
After constructing the lagged cross-state adoption features, we define several forecasting variants to compare how different information sources affect predictive performance. Each variant predicts the next-period AI adoption rate of state $s_i$ using the target state's prior adoption trend and, depending on the variant, one or more lagged cross-state adoption features. Table~\ref{tab:model-variants} summarizes the forecasting variants analyzed in this study. We denote each forecasting variant by $M_{\mathcal{C}}$, where $\mathcal{C}$ indicates the set of information sources included in the model. The baseline variant, $M_{\text{hist}}$, uses only the target state's prior adoption trend. Variants that include cross-state adoption features are denoted by their corresponding sources:  \textit{nat} for national, \textit{geo} for geographic, and  \textit{wcn} for workforce-composition-based features. 
\begin{table}[htbp]
\centering
\caption{Forecasting variants used to evaluate different cross-state adoption features. Check marks indicate the features included in each variant.}
\label{tab:model-variants}
\begin{tabular}{l|cccc}
\hline
Variant & History (hist) & National (nat) & Geographic (geo) & Workforce Composition (wcn) \\
\hline
$M_{\text{hist}}$ & \checkmark &  &  &  \\
$M_{\text{nat}}$ & \checkmark & \checkmark &  &  \\
$M_{\text{geo}}$ & \checkmark &  & \checkmark &  \\
$M_{\text{wcn}}$ & \checkmark &  &  & \checkmark \\
$M_{\text{nat,geo}}$ & \checkmark & \checkmark & \checkmark &  \\
$M_{\text{nat,wcn}}$ & \checkmark & \checkmark &  & \checkmark \\
$M_{\text{geo,wcn}}$ & \checkmark &  & \checkmark & \checkmark \\
$M_{\text{all}}$ & \checkmark & \checkmark & \checkmark & \checkmark \\\hline
\end{tabular}
\end{table}

\section{Experimental Setup}
\label{sec:setup}
\subsubsection{\textbf{Data Description.}}
\label{sec:data-description}
We use publicly available data from the U.S. Census Bureau, the U.S. Bureau of Labor Statistics, and the O*NET Resource Center to construct state-level AI adoption trends and cross-state adoption features. The BTOS is administered biweekly. For this study, we use 61 biweekly observations for each of the 50 states, covering the period from September 11, 2023, to April 12, 2026~\cite{census_btos_data}. We create data samples using non-overlapping sliding windows of length (K+1), where each window contains $K$ lagged biweekly observations and one prediction target for the following biweekly period. We evaluate $K \in \{1,2,3,4,5,6\}$, yielding $1072$, $650$, $489$, $343$, $265$, and $231$ samples, respectively, after removing observations with missing values. The sample size decreases as $K$ increases because each non-overlapping window spans a longer portion of the available time series, resulting in fewer distinct samples. Each sample uses a target state's previous $K$ AI adoption values to predict its next-period adoption rate. The same data samples are used to construct lagged cross-state adoption features for the forecasting variants. To construct the workforce cross-state graph, we use 2022 data from the Quarterly Census of Employment and Wages (QCEW), Occupational Employment and Wage Statistics (OEWS), and O*NET so that all workforce-composition features precede the 2023--2026 prediction period. From QCEW~\cite{bls_qcew_data}, we compute within-state employment shares across 20 major industry sectors. We combine OEWS data~\cite{bls_oews_data} with O*NET ability ratings~\cite{Onet_abilities_data} to construct state-level weighted skill scores for cognitive, psychomotor, and physical abilities across $830$ matched occupations. These industry employment shares and occupational skill scores define the workforce composition representation used to identify workforce-composition-similar states.
\subsubsection{\textbf{Metrics.}}
\label{sec:metrics}
We evaluate forecasting performance using RMSE, MAE, and $R^2$ \cite{chicco2021coefficient}. RMSE penalizes large errors more strongly, while MAE measures the average absolute error; lower values indicate better accuracy. $R^2$ measures explained variation, with higher values indicating better fit. 

\subsubsection{\textbf{Baselines.}}
\label{sec:baselines}
We evaluate several models to assess how different cross-state adoption features affect forecasting performance. The models include linear regression (LR), random forest (RF), and XGBoost (XGB), each evaluated across the variants in Table~\ref{tab:model-variants} \cite{yoon2021forecasting}. We additionally include two univariate time-series benchmarks: autoregressive integrated moving average (ARIMA) and exponential smoothing (ETS). Finally, we include a persistence baseline (PB), which predicts that a state’s next AI adoption rate equals its most recent observed value: $\hat{a}_{t_{N+1}}^{s_i} = a_{t_N}^{s_i}$.
\subsubsection{\textbf{Implementation Setup.}}
All analyses were conducted using Python 3 on a MacBook Air with an 8-core M1 chip, 8 GB of memory, and macOS Sonoma. We report performance using five-fold time-split cross-validation to preserve the temporal ordering of the data and reduce the risk of information leakage from future observations. For the workforce composition feature, we set $n=5$ and select up to the five most similar states as workforce composition neighbors, retaining only neighbors with similarity greater than or equal to $0.70$.

\section{Result Analysis}
\label{sec:result}

\subsubsection{RQ1: Do Cross-State Adoption Features Improve State-Level AI Adoption Forecasting Beyond a State's own Prior Adoption Trend?}
\begin{figure}[htbp]
    \centering
    \includegraphics[width=\textwidth]{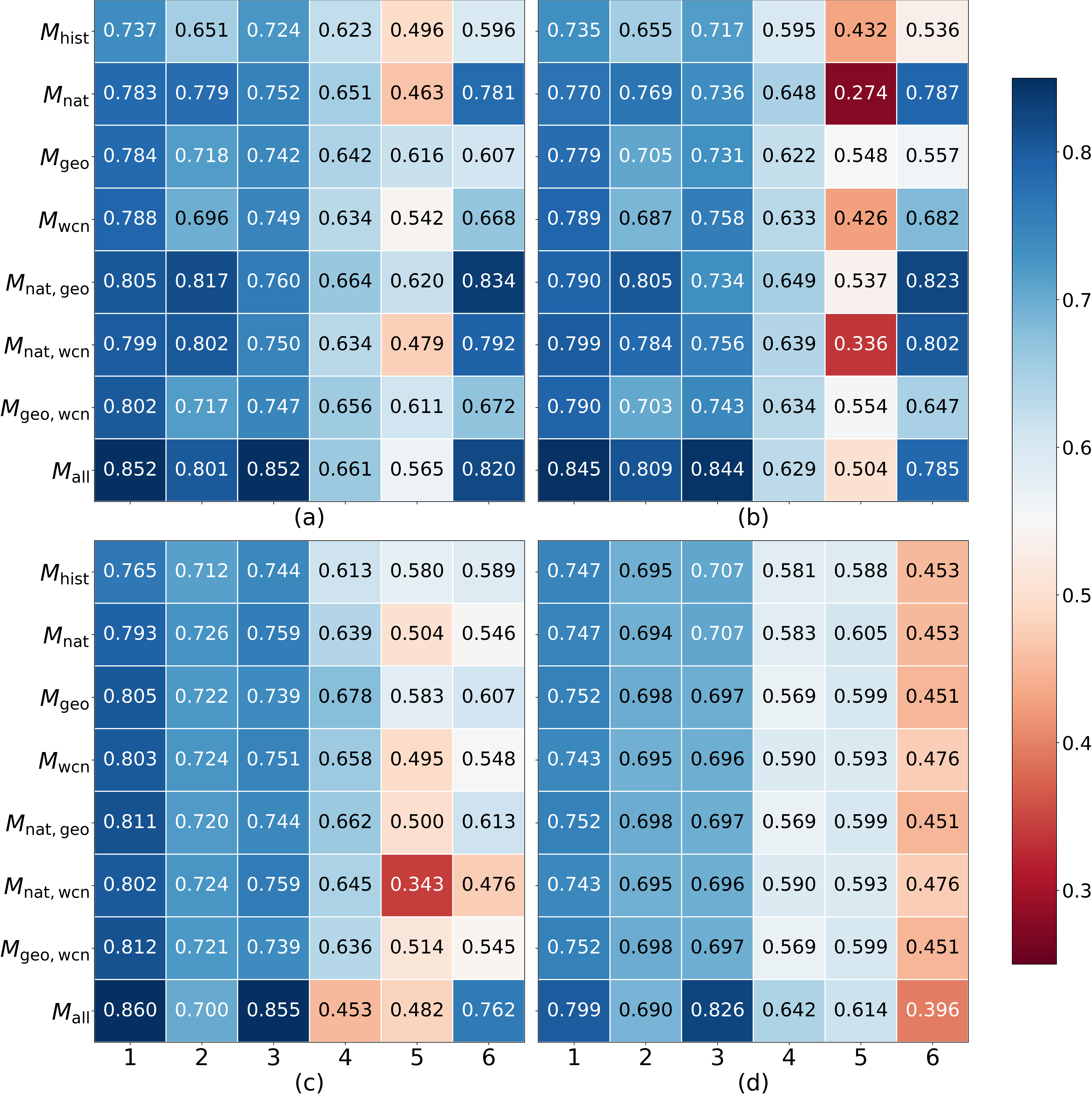}
    \caption{Mean cross-validated $R^2$ across different variants and historical horizon $K$ for four predictive models: (a) RF, (b) XGB, (c) LR, and (d) ETS.}
    \label{fig:r2_heatmaps}
\end{figure}

\begin{figure}[htbp]
    \centering
    \includegraphics[width=\textwidth]{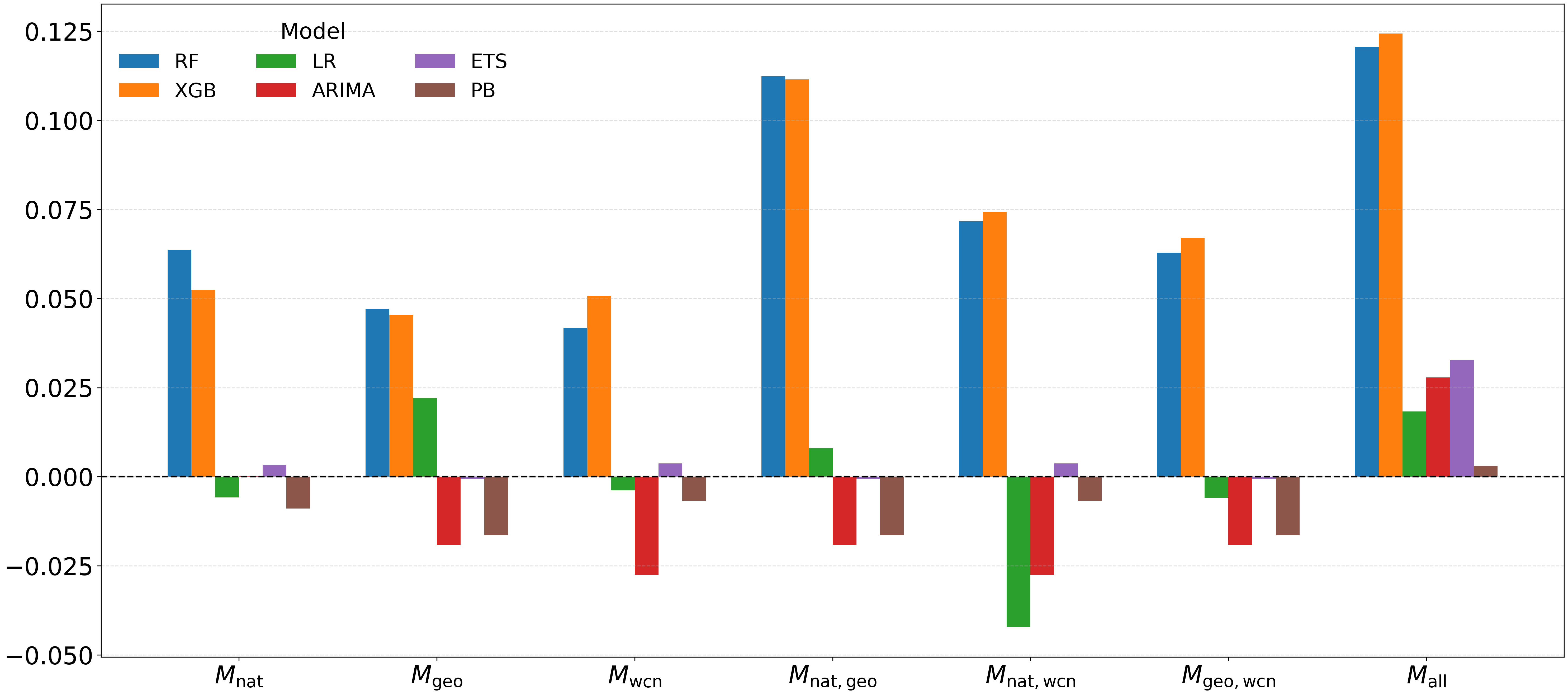}
    \caption{Mean incremental $R^2$ improvement of forecasting variants over $M_{\mathrm{hist}}$. Positive values indicate improved performance; negative values indicate lower performance.}
    \label{fig:incremental_r2_bar}
\end{figure}

Figure~\ref{fig:r2_heatmaps} shows that cross-state variants generally improve forecasting performance over $M_{\mathrm{hist}}$, which uses only a state's own prior AI adoption trend. Across many model-window combinations, variants incorporating national adoption patterns, geographic neighboring-state patterns, workforce-composition-similar state patterns, or their combinations achieve higher $R^2$ values, suggesting that cross-state adoption features provide useful predictive information. To quantify this added value, Figure~\ref{fig:incremental_r2_bar} reports $\Delta R^2 = R^2(M_x) - R^2(M_{\mathrm{hist}})$. RF and XGB show positive gains across all cross-state variants, while LR shows little to no visible improvement, indicating that these features are most useful for flexible nonlinear models. ETS shows modestly positive differences for several variants, while ARIMA and PB generally perform below the history-only specification except for $M_{all}$. Because these models do not incorporate cross-state adoption features, the observed differences likely reflect variation in the evaluated samples rather than gains from the added features. Performance improvements are also not uniform, particularly for longer time-series windows. The effect of the number of input lags $K$ is also non-monotonic: longer windows provide more temporal information, but they also reduce the number of available training samples, making performance comparisons across $K$ less straightforward.\\
\textbf{Key Takeaway.} Cross-state adoption features improve forecasting beyond a state's own prior adoption trend, especially for nonlinear models such as RF and XGB.

\subsubsection{RQ2: Which Type of Cross-State Adoption Feature Contributes Most to Forecasting Performance?}
Figure~\ref{fig:incremental_r2_bar} shows that all cross-state variants improve on $M_{\mathrm{hist}}$ on average. $M_{\mathrm{all}}$ achieves the strongest overall performance, suggesting that national, geographic, and workforce-composition-based features jointly provide the most useful predictive signal. Among the single-feature variants, $M_{\mathrm{nat}}$ performs best, though only marginally, indicating that broad national adoption dynamics are an important source of cross-state information. Adding geographic information further improves performance, as shown by $M_{\mathrm{nat,geo}}$, while the inclusion of workforce-composition information in $M_{\mathrm{all}}$ produces the highest average performance, although the gain over $M_{\mathrm{nat,geo}}$ is modest.

To better understand this pattern, we conduct a correlation analysis of the cross-state features. The workforce-composition feature is highly correlated with both the national feature ($r=0.88$) and the geographic feature ($r=0.90$), while the national and geographic features are also strongly correlated ($r=0.88$). These correlations indicate that the three feature groups capture overlapping adoption information. This overlap may also partly explain the weaker performance of LR, as highly correlated predictors can make coefficient estimates less stable when training data are limited.

Despite these high correlations, SHAP attribution remained distributed across the feature groups in both RF and XGB. State history received the highest median mean absolute SHAP value in both models (RF: $0.32$; XGB: $0.38$), followed by workforce-composition features (RF: $0.26$; XGB: $0.26$). National features had median values of approximately $0.23$ in both models, while geographic features had lower median values (RF: $0.05$; XGB: $0.08$) but showed substantial variation across window sizes. One possible explanation is that, as $K$ increases, additional and potentially redundant lagged predictors are introduced. Because the reported group-level measure averages feature-level SHAP values within each group, the models may distribute attribution across a larger number of correlated lagged variables, reducing the average per-feature SHAP value. 

\textbf{Key Takeaway.} Combining national, geographic, and workforce-composition-based cross-state adoption features achieves the best forecasting performance, although the high correlations and SHAP results indicate that these feature groups provide partly overlapping predictive information.

% \begin{table}[htbp]
% \centering
% \caption{Ranking of forecasting variants across window sizes and validation folds. Mean $\Delta R^2$ is measured relative to $M_{\mathrm{hist}}$. Significance is based on one-sided paired $t$-tests on matched fold-level $R^2$ values: strong, moderate, and marginal indicate $p<0.01$, $p<0.05$, and $p<0.10$, respectively.}
% \label{tab:avg_r2_variant_ranking_ttest}
% \begin{tabular}{lccccc}
% \hline
% Feature variant & Mean $R^2$ & Std. $R^2$ & Mean $\Delta R^2$ & $p$-value & Significance \\
% \hline
% $M_{\mathrm{all}}$ & 0.690 & 0.238 & 0.063 & 0.001 & Strong \\
% $M_{\mathrm{nat,geo}}$ & 0.681 & 0.173 & 0.054 & 0.000 & Strong \\
% $M_{\mathrm{nat}}$ & 0.652 & 0.190 & 0.025 & 0.015 & Moderate \\
% $M_{\mathrm{nat,wcn}}$ & 0.652 & 0.209 & 0.025 & 0.062 & Marginal \\
% $M_{\mathrm{geo}}$ & 0.651 & 0.134 & 0.025 & 0.006 & Strong \\
% $M_{\mathrm{geo,wcn}}$ & 0.650 & 0.158 & 0.023 & 0.030 & Moderate \\
% $M_{\mathrm{wcn}}$ & 0.645 & 0.151 & 0.018 & 0.019 & Moderate \\
% $M_{\mathrm{hist}}$ & 0.627 & 0.138 & -- & -- & Reference \\
% \hline
% \end{tabular}
% \end{table}

% \begin{figure*}[htbp]
%     \centering
%     \includegraphics[width=0.82\textwidth]
%     {Figures/SHAP_grouped_boxplot_no_outliers_same.png}
%     \caption{Distribution of mean absolute SHAP values across different historical horizon for each cross-state adoption information in RF and XGB.}
%     \label{fig:shap_boxplot}
% \end{figure*}

\subsubsection{RQ3: Do States Benefit Differently From Cross-State Adoption Features Information?}
\begin{figure}[htbp]
    \centering
    \includegraphics[width=\linewidth]{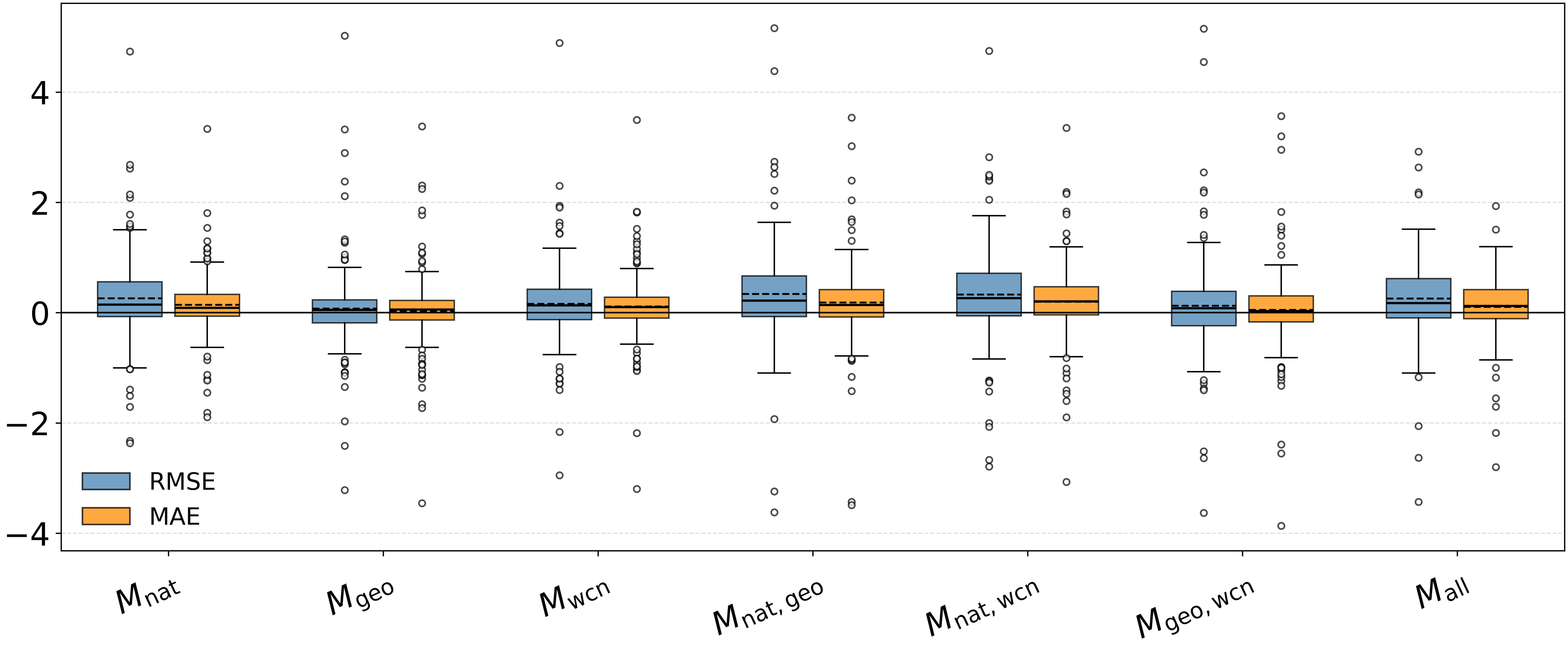}
    \caption{Distribution of average RMSE and MAE reductions across forecasting variants for the best-performing model, RF. Values above zero indicate improvement relative to $M_{\mathrm{hist}}$, while values below zero indicate worse performance.
    }
    \label{fig:rmse_reduction_boxplot}
\end{figure}

\begin{figure}[htbp]
    \centering
    \includegraphics[width=\textwidth]{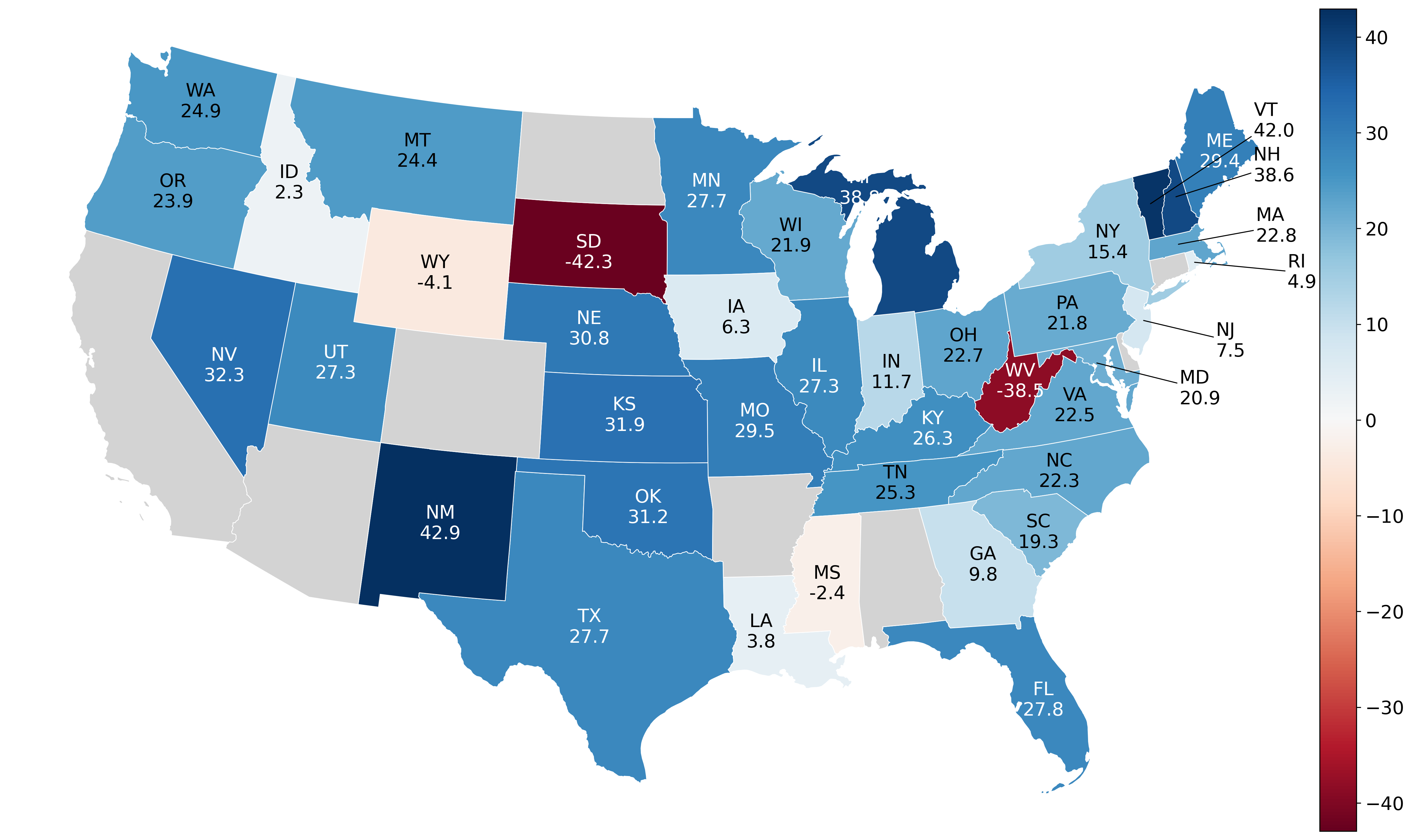}
    \caption{
   Average RMSE reduction relative to $M_{\mathrm{hist}}$ across states. For each state and window size $K$, we select the best-performing forecasting variant and compute the average RMSE reduction for that state across window lengths to maximize geographic coverage. Positive values indicate improved performance relative to $M_{\mathrm{hist}}$, negative values indicate worse performance, and gray indicates missing data.
    }
    \label{fig:state_benefit_map}
\end{figure}

To examine whether states benefit differently from cross-state adoption features, we compute the percentage reduction in state-level RMSE relative to $M_{\mathrm{hist}}$ using RF, which achieved the strongest overall performance. Figure~\ref{fig:rmse_reduction_boxplot} shows that the median reductions are slightly above zero for most cross-state variants, suggesting that these features improve forecasting performance on average. However, the wide spread of the distributions and the presence of negative values indicate that these improvements are not uniform across all states. Figure~\ref{fig:state_benefit_map} further illustrates this state-level heterogeneity. Some states experience substantial reductions in RMSE, while others show smaller gains or even worse performance. This suggests that states do not benefit equally from cross-state adoption features. One possible explanation is that AI adoption patterns vary across states, so cross-state features may be more useful for states whose adoption trends are better aligned with broader national, geographic, or workforce patterns.\\
\textbf{Key Takeaway.} Cross-state adoption features improve forecasting performance on average, but their benefits vary across states.

\section{Conclusion}
\label{sec:conclusion}
In this paper, we formulated state-level AI adoption across the United States as a temporal forecasting problem using emerging data from the U.S. Census Bureau's Business Trends and Outlook Survey. We examined whether national, geographic, and workforce-composition-based cross-state adoption features improve prediction beyond a state's own prior adoption trend. Our results show that these features generally improve forecasting performance, with the strongest overall performance achieved by combining all three sources of cross-state adoption information. State-level analysis further shows that these benefits vary across states.\\
\textbf{Limitations}. BTOS AI adoption data are relatively recent, limiting the length of the time series and the number of training samples. Our use of state-level aggregate adoption rates may mask variation across firms, industries, metropolitan areas, and demographic groups. Moreover, the national cross-state feature may partly capture the broader national adoption trend.
\\
\textbf{Future Work}. Future work can extend this framework as longer BTOS data becomes available by evaluating longer forecast horizons, stronger temporal validation strategies, and richer temporal models. Additional cross-state information, such as policy environments, firm size distributions, innovation activity, and industry-specific adoption patterns, may further improve forecasting at finer geographic or sectoral resolutions. Although our analysis focuses on the United States, the framework can be adapted to other countries where comparable regional AI adoption data are available.

\begin{credits}
\subsubsection{\ackname} K.S.R. thanks Inbong Kang, Sandra Stewart, and Maneechit Pattanapanchai for their valuable feedback on earlier drafts and for their assistance with data and resources.
\subsubsection{\discintname} The author has no competing interests to declare.
\subsubsection{Availability of Code.} The code and implementation details for this work are publicly available on GitHub at \url{https://github.com/kh170/Forecasting-AI-Adoption-Across-US-States}
\end{credits}

\bibliography{citations}
\bibliographystyle{splncs04}
\end{document}